\documentclass[10pt,twocolumn,letterpaper]{article}

\usepackage{cvpr}              
\definecolor{cvprblue}{rgb}{0.21,0.49,0.74}
\usepackage[pagebackref,breaklinks,colorlinks,allcolors=cvprblue]{hyperref}
\usepackage{tabularx}
\usepackage{array}

\def\confName{CVPR}
\def\confYear{2027}

\title{Peekaboo: Visibility-Adaptive World-Action Models for Occlusion-Robust UAV Tracking
}

\author{
Zile Guo$^{1,2,3}$ \quad
Enze Zhu$^{1,2,3}$ \quad
Zhan Chen$^{1,2}$ \quad
Kan Wei$^{1,2,3}$ \quad
Chang Tian$^{4}$ \\
Xiaoxuan Liu$^{1,2\dagger}$ \quad
Lei Wang $^{1,2}$ \\[4pt]
$^{1}$Aerospace Information Research Institute, Chinese Academy of Sciences, Beijing, China\\
$^{2}$Key Laboratory of Target Cognition and Application Technology,\\ Chinese Academy of Sciences, Beijing, China\\
$^{3}$School of Electronic, Electrical and Communication Engineering,\\ University of Chinese Academy of Sciences, Beijing, China \\
$^{4}$Beijing University of Chemical Technology, China\\[2pt]
{\small $^\dagger$Corresponding author} \\[2pt]
}

\begin{document}
\maketitle
\begin{abstract}
Unmanned aerial vehicle (UAV) active tracking has shown promise in applications such as public security, search and rescue, and wildlife conservation.
However, occlusions encountered during tracking degrade target observations, requiring the UAV to exploit reliable temporal cues to infer target motion and perform corrective maneuvers to restore tracking.
Existing UAV tracking benchmarks rarely combine expert demonstrations of proactive visibility maintenance and occlusion recovery with systematic closed-loop evaluation, making it difficult for models to learn visibility-adaptive prediction and corrective control.
We propose \textbf{Peekaboo}, a dual--stream world--action framework centered on \textbf{Visibility-Modulated Adaptive Coordination (VMAC)}. VMAC uses target visibility scores to coordinate world modeling and action generation, selectively weighting historical world features for action planning while coupling predicted dynamics with control through observation gaps.
We further introduce \textbf{PeekTrack}, a benchmark combining four target-motion patterns with five visibility regimes. PeekTrack provides 200K expert-demonstration windows with visibility scores to support Peekaboo's two-stage visibility curriculum. The fixed test set of 248 held-out routes enables systematic closed-loop evaluation of tracking continuity and occlusion recovery, including zero-shot cross-environment generalization.
Peekaboo achieves 95.83\% reacquisition success rate, exceeding the strongest baseline by 14.58 percentage points, demonstrating effective visibility-adaptive coordination for robust UAV tracking under occlusion.
\end{abstract}
    
\section{Introduction}
\label{sec:intro}

\begin{figure*}[t]
    \centering
    \includegraphics[width=\textwidth]{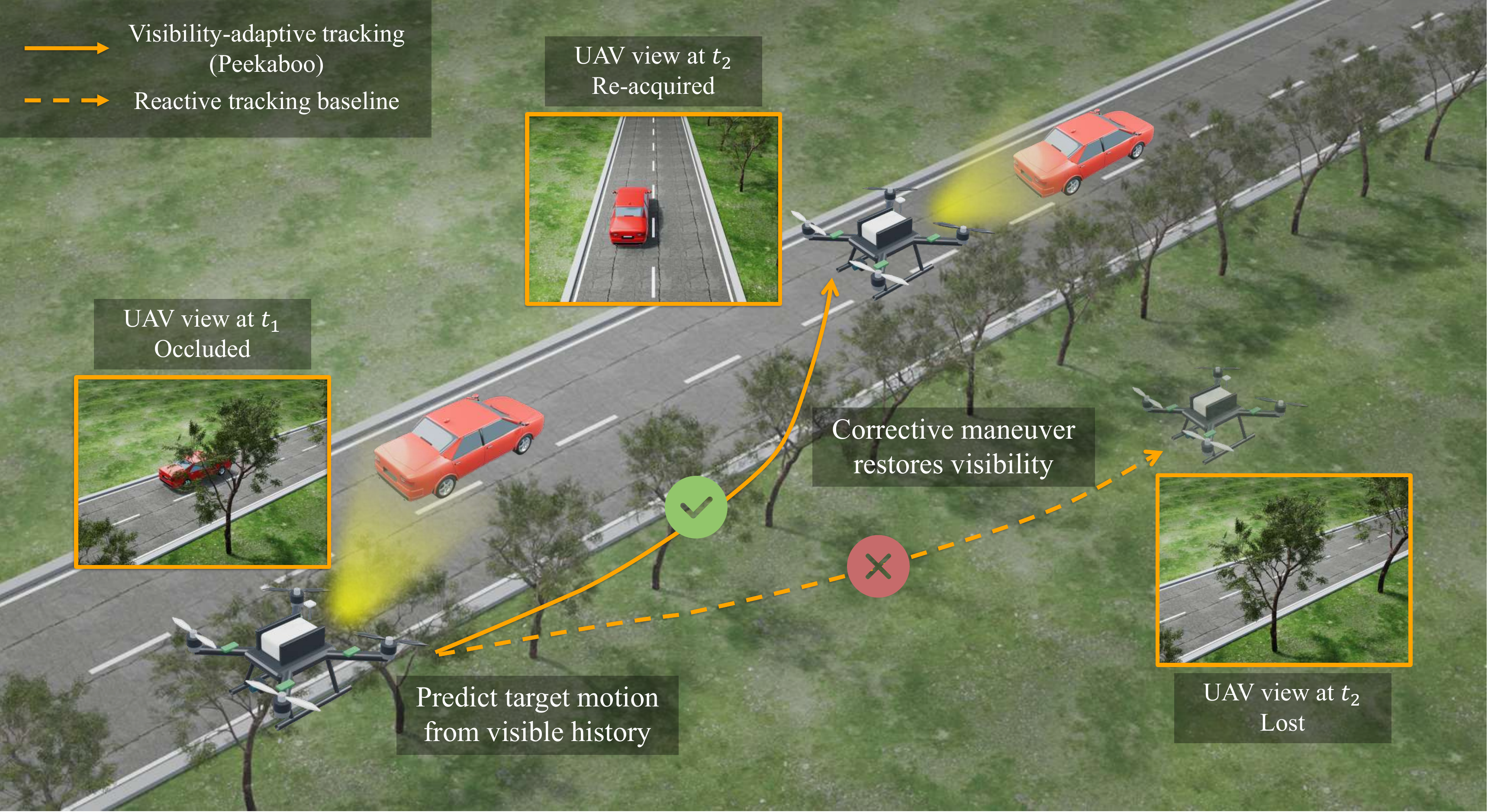}
    \caption{
        \textbf{Motivation of visibility-adaptive tracking.}
        When a moving target is occluded by roadside trees ($t_1$),
        passive tracking loses the target due to degraded observations (dashed trajectory).
        Our approach exploits reliable temporal cues to infer target motion during occlusion
        and generates corrective maneuvers to restore visibility ($t_2$), successfully reacquiring the target (solid trajectory).
    }
    \label{fig:motivation}
\end{figure*}

Unmanned aerial vehicle (UAV) tracking systems must maintain target 
visibility through coordinated perception and control. In open environments, 
buildings and vegetation create observation gaps where traditional methods 
fail to maintain tracking continuity. Effective recovery requires inferring 
target motion from visible history and executing corrective maneuvers—a 
visibility-adaptation challenge current methods struggle with.

Existing UAV tracking benchmarks primarily provide prerecorded videos and target annotations~\cite{Muller_2018_ECCV,Du_2018_ECCV,zhu2021detection}, while resources combining expert demonstrations of visibility maintenance and occlusion recovery, continuous visibility annotations, and systematic closed-loop evaluation remain limited. Existing UAV active tracking methods address perception--control coupling through visibility-aware trajectory optimization~\cite{eva}, confidence-aware estimation and planning~\cite{oa_vat}, predictive world models~\cite{aadworlds}, and reinforcement learning~\cite{gc_vat}. Despite these different paradigms, they struggle to adaptively weight temporal evidence as recent observations become unreliable under occlusion and earlier observations grow outdated. Consequently, errors in target inference can propagate into control decisions and delay target reacquisition. This raises a key question: \textit{how can active tracking systems selectively exploit temporal evidence to guide prediction and control as target visibility changes?}

We address this challenge through \textbf{visibility-adaptive coordination} between world modeling and action planning.
We propose \textbf{Peekaboo}, a dual-stream architecture that separates predictive target-state estimation and multi-step control generation into specialized streams, connected by \textbf{Visibility-Modulated Adaptive Coordination (VMAC)}.
VMAC regulates cross-stream coordination through visibility-biased attention from world to action and visibility-conditioned gating in both directions, enabling reliable temporal evidence to guide control while allowing planned actions to ground world predictions.
We further introduce \textbf{PeekTrack}, a structured motion-occlusion benchmark for UAV active tracking. PeekTrack systematically combines four target motion patterns with five visibility regimes, ranging from predominantly visible scenes to prolonged full occlusion, and provides frame-level visibility annotations. The training split comprises 200K windows with temporally aligned observations and visibility scores, target-state ground truth, and expert control demonstrations, supporting Peekaboo's two-stage visibility curriculum and enabling supervised learning of corrective maneuvers under occlusion. For closed-loop evaluation, PeekTrack defines 248 held-out test routes spanning seen and unseen environments, facilitating systematic assessment of tracking continuity, visibility recovery performance, and zero-shot cross-environment generalization. Experiments demonstrate that Peekaboo achieves strong occlusion recovery, improved occlusion-specific tracking success, and competitive overall tracking and spatial following across seen and unseen environments.

In summary, our contributions are:
\begin{itemize}
\setlength{\itemsep}{0pt}
\setlength{\topsep}{2pt}
\item We introduce \textbf{PeekTrack}, a benchmark that combines expert demonstrations of proactive visibility maintenance and post-occlusion recovery with unified closed-loop evaluation on 248 held-out routes.
\item We propose \textbf{Peekaboo}, a dual-stream world--action framework in which \textbf{VMAC} uses target visibility scores to modulate bidirectional information flow between world modeling and action generation.
\item Closed-loop experiments demonstrate strong occlusion recovery, improved occlusion-specific tracking success, and competitive overall tracking and spatial following across seen and unseen environments.
\end{itemize}

\section{Related Work}
\label{sec:related work}

\subsection{UAV Active Tracking}
UAV active tracking requires coordinating target estimation with motion control to maintain or recover target visibility.
Optimization-based and modular systems address this coupling through visibility-aware trajectory optimization~\cite{elastic_tracker,eva}, integrated perception and control~\cite{fan}, or confidence-aware estimation and occlusion-recovery planning~\cite{oa_vat}.
These approaches provide effective planning and reacquisition mechanisms, but their performance often depends on accurate intermediate target estimates during observation gaps.

Learning-based methods couple perception and control more directly~\cite{luo2020activeobjecttracking}.
D-VAT and GC-VAT learn tracking policies through reinforcement learning~\cite{dvat,gc_vat}, YOPOv2-Tracker predicts motion primitives through differentiable trajectory-cost supervision~\cite{yopo}, and TrackVLA jointly learns target recognition and trajectory planning~\cite{trackvla}.
However, explicitly adapting the use of temporal evidence and the coordination between prediction and control to changing target visibility remains underexplored.

\subsection{Occlusion-Aware Tracking and Recovery}
Occlusion-aware trackers address degraded observations through motion prediction~\cite{dendorfer2022quovadis}, temporal context modeling~\cite{Gao_2023_ICCV}, and target re-detection~\cite{Wu_2025_CVPR,Doersch_2023_ICCV,Karaev_2025_ICCV,Dai_2020_CVPR}.
Although these strategies improve robustness in recorded videos, they cannot actively change camera motion to improve future observations.
In UAV active tracking, occlusion has been addressed through visibility-aware trajectory optimization and confidence-guided recovery planning~\cite{elastic_tracker,eva,oa_vat}.
These methods incorporate visibility into state estimation and trajectory planning to maintain or recover target observations.

\subsection{World Models for Embodied Control}
World models learn predictive representations of environment dynamics to support planning and decision-making~\cite{hansen2024tdmpc2,pmlr-v97-hafner19a}.
Dreamer and its variants~\cite{dreamer,dreamerv2,dreamerv3} learn policies through imagined trajectories in latent space, while DayDreamer~\cite{daydreamer} extends world model-based learning to physical robots.
In autonomous driving, MILE~\cite{mile} and Think2Drive~\cite{think2drive} leverage learned world models for policy learning and planning.
For UAV tracking specifically, AaDWorlds~\cite{aadworlds} employs altitude-aware dual world models to balance target visibility with flight safety.
Despite these advances, maintaining reliable tracking under intermittent observations remains challenging due to the coupling between target-state uncertainty, UAV actions, and future visibility.
\section{Method}
\label{sec:method}

\subsection{Preliminaries}

At each time step $t$, the UAV observes $T$ egocentric RGB frames $\mathbf{I}_t\in\mathbb{R}^{T\times3\times H\times W}$ and $T_d$ depth maps $\mathbf{D}_t\in\mathbb{R}^{T_d\times1\times H_d\times W_d}$ from its onboard camera, along with target segmentation masks $\mathbf{M}_t\in\{0,1\}^{T\times1\times H\times W}$. The visibility estimator predicts a visibility score
$\hat{\rho}_{\tau}\in[0,1]$ for each frame
$\tau\in\{t-T+1,\ldots,t\}$ in the historical window.
These scores form the sequence
$\widehat{\boldsymbol{\rho}}_t
=[\hat{\rho}_{t-T+1},\ldots,\hat{\rho}_t]^\top
\in[0,1]^T$, whose last element $\hat{\rho}_t$ is the latest visibility estimate. We denote the ground-truth visibility at frame $\tau$ by $\rho_\tau^{\mathrm{GT}}$.
The UAV state $\mathbf{s}^{\mathrm{uav}}_t\in\mathbb{R}^{13}$ encodes position, velocity, orientation, and body dimensions, while the control context $\mathbf{c}_t$ includes previously issued commands and their scheduling information.
Following common practice in egocentric navigation, all geometric quantities are expressed in a UAV-centric frame aligned with the observation-time heading and held fixed throughout the prediction horizon.

The target state $\mathbf{s}^{\mathrm{tar}}=[\boldsymbol{\delta}^{\top}, \mathbf{g}^{\top}, \mathbf{b}^{\top}, \psi]^{\top}\in\mathbb{R}^{10}$ comprises relative position $\boldsymbol{\delta}$, geometric features $\mathbf{g}$ containing distance, azimuth, and elevation, bounding box dimensions $\mathbf{b}$, and relative yaw $\psi$.
This representation captures the target's geometry with respect to the UAV, serving as both the prediction target for the world stream and the ground-truth supervision signal during training.

\noindent\textbf{Learning objective.}
We train a policy $\pi_\theta$ on expert demonstrations to map observations and states to future target states and control commands:
\begin{equation}
\pi_\theta:
\left(
\mathbf{I}_t,
\mathbf{D}_t,
\mathbf{M}_t,
\widehat{\boldsymbol{\rho}}_t,
\mathbf{s}_t^{\mathrm{uav}},
\mathbf{c}_t
\right)
\mapsto
\left(
\hat{\mathbf{S}}_t^{\mathrm{tar}},
\hat{\mathbf{A}}_t
\right).
\label{eq:policy}
\end{equation}
where $\hat{\mathbf{S}}_t^{\mathrm{tar}}
\in\mathbb{R}^{10\times d_s}$
denotes the predicted sequence of ten future target states, and $\hat{\mathbf{A}}_t\in\mathbb{R}^{10\times4}$ is the ten-step control sequence.
The training objective jointly optimizes target-state prediction, action imitation, and visibility estimation (Sec.~\ref{sec:training}).

\begin{figure*}[t]
    \centering
    \includegraphics[width=\textwidth]{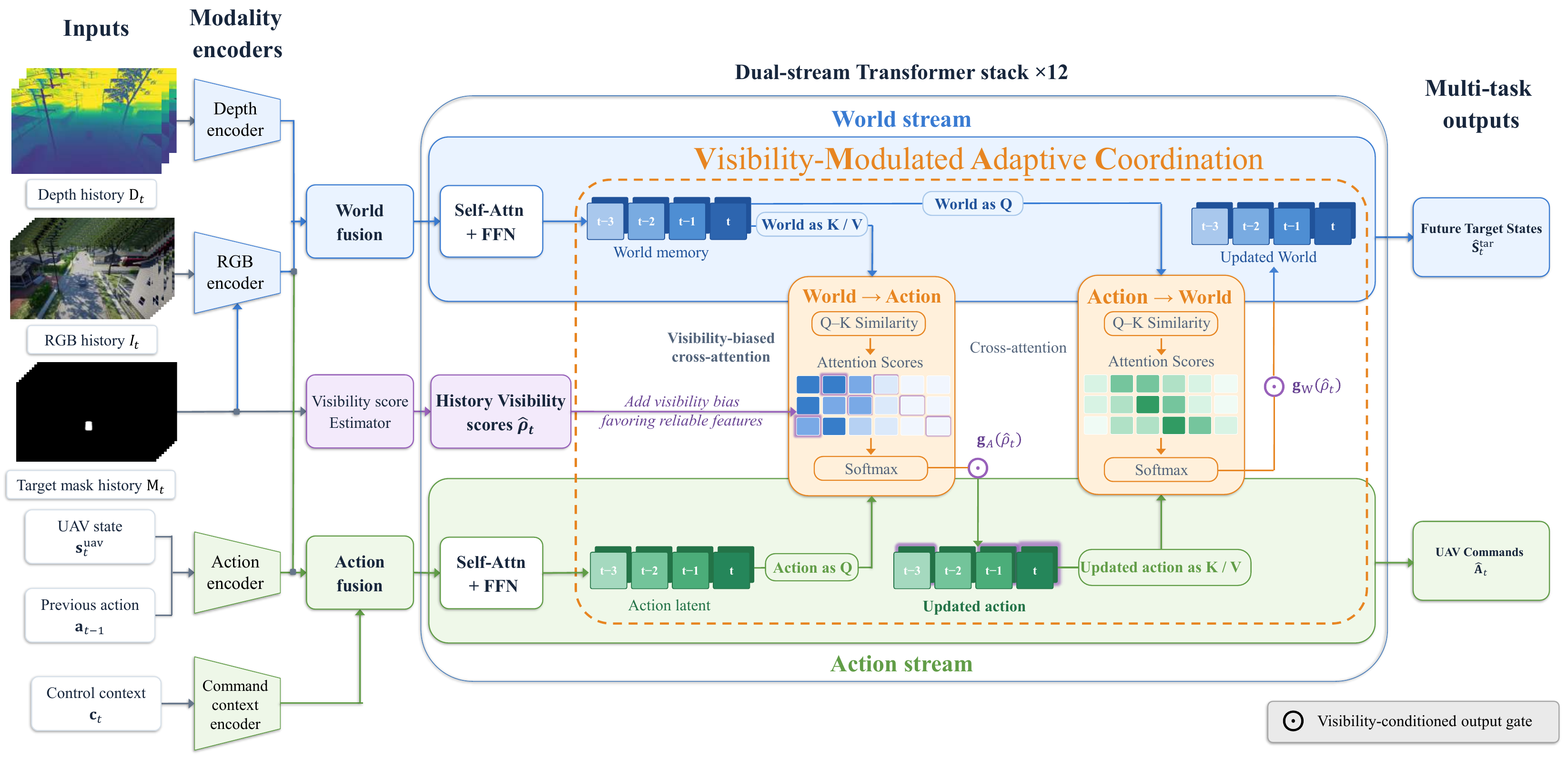}
    \caption{
        Overview of the proposed Peekaboo architecture.
        The world stream predicts future target states,
        while the action stream generates multi-step control
        commands. VMAC coordinates bidirectional information exchange by biasing cross-attention toward historically visible temporal features as current observations degrade, enabling the action stream to focus on reliable predictive cues during occlusion.
    }
    \label{fig:architecture}
\end{figure*}

\subsection{Architecture Overview}
\label{sec:architecture}

Peekaboo comprises two specialized transformer streams
operating in parallel (Fig.~\ref{fig:architecture}):
a \textbf{world stream} $\mathcal{W}$ that models target
state from multi-modal observations
$(\mathbf{I}_t, \mathbf{D}_t, \mathbf{M}_t)$,
and an \textbf{action stream} $\mathcal{A}$ that
generates control sequences from multi-modal context
including visual features, UAV state
$\mathbf{s}^{\mathrm{uav}}_t$, and committed action
history $\mathbf{c}_t$.

\noindent\textbf{World stream.}
A visibility-conditioned encoder processes RGB frames
and target masks: mask features guide spatial pooling
of RGB representations.
The pooled visual features are concatenated with depth
features from a single-channel ResNet--18, then linearly
projected to world-stream dimension $d_w$~\cite{He_2016_CVPR}.
Temporal self-attention layers aggregate motion patterns
across the $T$-frame history.
A prediction head decodes world features into a sequence of ten future relative target states $\hat{\mathbf{S}}^{\mathrm{tar}}_{t}$
at a 1s horizon in the UAV heading frame. A lightweight mask-based estimator infers per-frame visibility scores
$\widehat{\boldsymbol{\rho}}_t\in[0,1]^T$ from the input history, providing the visibility signal for VMAC.

\noindent\textbf{Action stream.}
Visual and UAV--action features are concatenated and projected to
action-stream dimension $d_a$.
The committed-action context embedding is then added to each token.
Temporal self-attention models action dependencies.
A single-trajectory MLP head predicts a sequence of
ten continuous 4D control commands
$\hat{\mathbf{u}}_{t:t+10}\in\mathbb{R}^{10\times 4}$
in the observation-time heading frame.
Each command specifies forward, right, and downward velocities together
with a relative yaw increment, covering
approximately 1 second of future control conditioned on
the current command prefix and handover timing.

\noindent\textbf{Cross-stream coordination.}
Among the 12 transformer layers in each stream,
we apply cross-attention at six layers
$\{1,3,5,7,9,11\}$ via
\textbf{Visibility-Modulated Adaptive Coordination (VMAC)}
(\S\ref{sec:vmac}).
This allows world features---supervised by future target
states---to inform action planning, while action features
ground world modeling with planned UAV motion.
VMAC adaptively regulates the temporal attention
distribution in world-to-action flow based on historical
visibility, enabling the action planner to preferentially
leverage reliable predictive cues under occlusion.

\subsection{Visibility-Modulated Adaptive Coordination}
\label{sec:vmac}

We now detail VMAC, our mechanism for visibility-aware
cross-stream attention.

\noindent\textbf{Motivation.}
During occlusion, however, the action stream must
draw on the world stream's temporally aggregated
features to plan through the blind gap.
A key challenge is that not all historical world
features are equally reliable: time steps with low
visibility yield noisier representations.
This motivates \textbf{visibility-biased attention}:
dynamically favoring historically visible temporal
cues as current observability degrades, enabling
the action planner to focus on trustworthy predictive
features when reactive observations are unavailable.


\noindent\textbf{Visibility-biased attention logits.}
Standard cross-attention from action queries to world
keys computes attention logits
$\mathbf{S}^{(\ell)}_h\in\mathbb{R}^{T_q\times T_k}$
for each head $h$ via query-key dot products.
At interaction layers, we inject a per-head visibility
bias into the world-to-action logits before the softmax:
\begin{equation}
\begin{aligned}
\widetilde{\mathbf S}_h^{(\ell)}
&= \mathbf S_h^{(\ell)}
+ \gamma_h^{(\ell)}
\log\left[
\epsilon+(1-\epsilon)
\widehat{\boldsymbol{\rho}}_t
\right],\\
\gamma_h^{(\ell)}
&= \beta_{0,h}^{(\ell)}
+ \beta_{1,h}^{(\ell)}(1-\hat{\rho}_t).
\end{aligned}
\label{eq:vmac}
\end{equation}
where $\hat{\rho}_t\in[0,1]$ denotes the latest visibility estimate,
$\widehat{\boldsymbol{\rho}}_t\in[0,1]^{T_k}$ contains the historical
visibility scores associated with the keys, and $\epsilon=0.05$ ensures
numerical stability of the logarithmic term. The bias is broadcast across
query positions, and $\beta_{0,h}^{(\ell)},\beta_{1,h}^{(\ell)}>0$ are
learnable parameters for each layer and attention head.

The strength multiplier grows from
$\beta^{(\ell)}_{0,h}$ under high visibility to
$\beta^{(\ell)}_{0,h}+\beta^{(\ell)}_{1,h}$
under full occlusion, amplifying bias magnitude as current
observability drops, while the temporal confidence
term
$\log[\epsilon+(1-\epsilon)\hat{\boldsymbol{\rho}}]$
suppresses attention to low-visibility keys.
Unlike uniform gating of fused features, this
logit-level modulation differentially weights temporal
positions based on their historical reliability:
as current visibility decreases, VMAC strengthens
the preference for historically visible temporal cues.

\noindent\textbf{Asymmetric coordination with output gating.}
We apply visibility bias exclusively to the
world-to-action pathway ($\mathcal{W}\to\mathcal{A}$).
In addition to the logit-level bias, both pathways use learnable
output gates, conditioned on the current visibility and the query
stream's latest temporal feature, that scale cross-attention
outputs channel-wise before residual updates.
The two streams are updated sequentially at
interaction layers:

\begin{equation}
\begin{aligned}
\mathbf{A}^{(\ell)}
=
\operatorname{LN}\Big(
&\mathbf{A}^{(\ell-1)}
+
\mathbf{g}^{(\ell)}_A(\hat{\rho}_t)
\odot\\
&\operatorname{CA}_{\mathrm{vis}}
\big(
\mathbf{A}^{(\ell-1)},
\mathbf{W}^{(\ell-1)}
\big)
\Big),
\end{aligned}
\label{eq:world_to_action}
\end{equation}

\begin{equation}
\begin{aligned}
\mathbf{W}^{(\ell)}
=
\operatorname{LN}\Big(
&\mathbf{W}^{(\ell-1)}
+
\mathbf{g}^{(\ell)}_W(\hat{\rho}_t)
\odot\\
&\operatorname{CA}
\big(
\mathbf{W}^{(\ell-1)},
\mathbf{A}^{(\ell)}
\big)
\Big),
\end{aligned}
\label{eq:action_to_world}
\end{equation}
where $\operatorname{CA}_{\mathrm{vis}}$
denotes visibility-biased cross-attention
(with logit-level modulation per Eq.~\eqref{eq:vmac})
and $\operatorname{CA}$ denotes standard
cross-attention.
Critically, the world stream update uses the refined
action features $\mathbf{A}^{(\ell)}$ rather than
$\mathbf{A}^{(\ell-1)}$, establishing sequential
bidirectional flow: world reasoning first informs
action planning, then the refined action plan grounds
world predictions.
The asymmetry---logit-level bias only in
$\mathcal{W}\to\mathcal{A}$---reflects their distinct
roles: action planning critically depends on reliable
predictive cues under occlusion, while ego-motion
grounding benefits from the full temporal context
regardless of target observability.
This asymmetric design preserves task-specific specialization while adapting information flow to changing observability.

\begin{figure*}[t]
    \centering
    \includegraphics[width=0.95\textwidth]{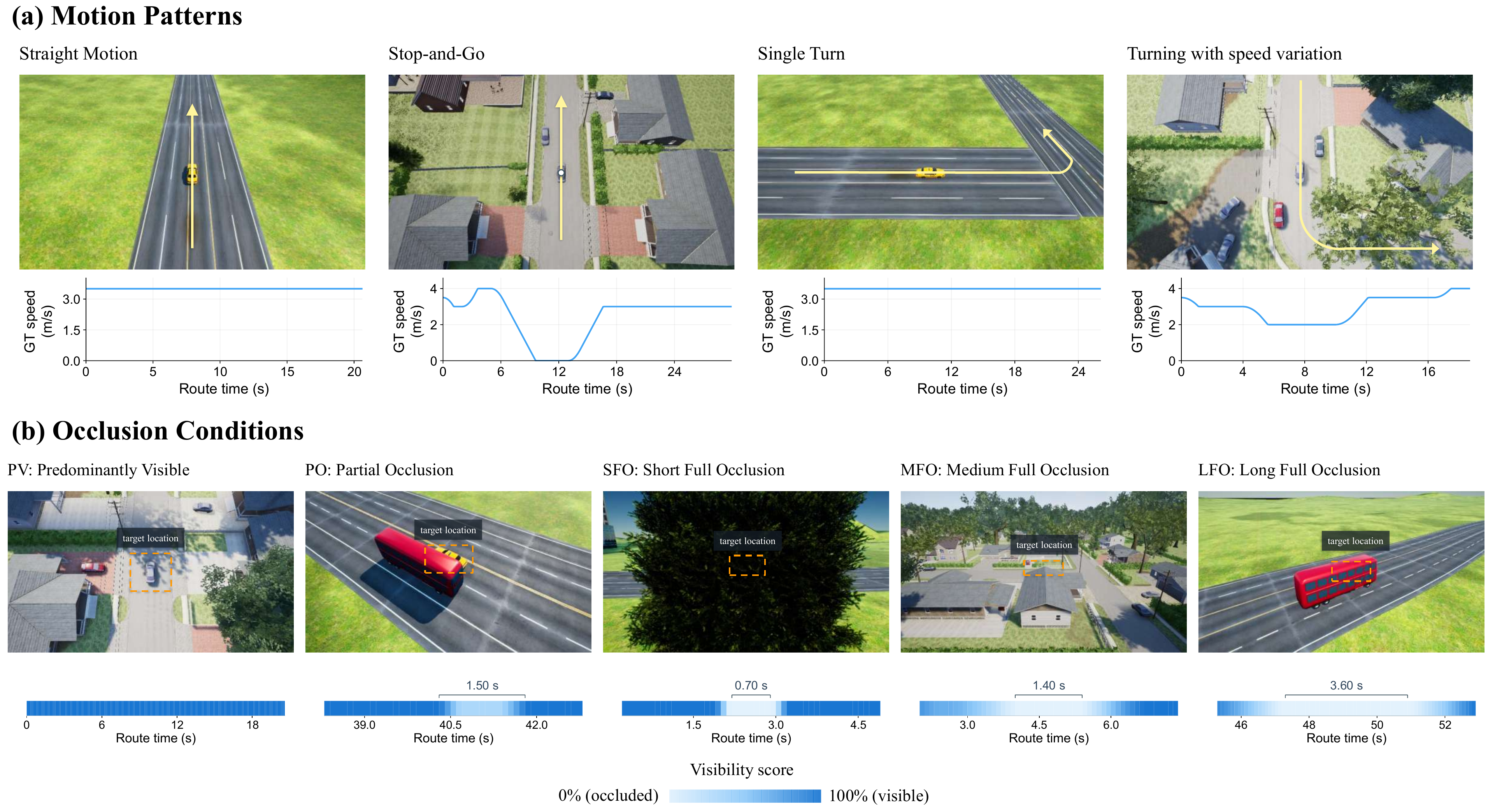}
    \caption{
        Overview of the PeekTrack benchmark.
        The benchmark covers five visibility regimes,
        and diverse target motion patterns.
    }
    \label{fig:peektrack}
\end{figure*}

\subsection{PeekTrack: A Visibility-Stratified UAV Active Tracking Benchmark}
\label{sec:dataset}

Existing UAV tracking benchmarks predominantly focus on visual localization in prerecorded sequences or open-loop trajectory prediction~\cite{li2022uav,Ye_2026_CVPR,Fan_2019_CVPR,Muller_2018_ECCV,Zheng_2023_ICCV,mueller2016eccv-benchmark}.
While recent simulation-based approaches have advanced occlusion-aware evaluation, assessing active recovery requires systematically examining how target motion, viewpoint obstruction, and executed UAV actions interact under changing visibility.
To this end, we introduce \textbf{PeekTrack}, a visibility-stratified benchmark designed to evaluate active tracking across diverse motion-occlusion conditions.

\noindent\textbf{Systematic Motion--Occlusion Coverage.} 
PeekTrack combines four target motion patterns---straight motion,
speed variation with stop-and-go, turning, and combined turning
with speed changes---with five visibility regimes.
Predominantly Visible (PV) trajectories maintain
$\rho^{\mathrm{GT}} \geq 0.98$ throughout.
Partial Occlusion (PO) contains no full occlusion but at least
one continuous partial occlusion lasting $\geq 0.5\,\mathrm{s}$.
Short, Medium, and Long Full Occlusion (SFO, MFO, LFO)
correspond to maximum continuous full-occlusion durations
of 0--1\,s, 1--2\,s, and 2--5\,s, respectively.
Each trajectory provides visibility scores
$\rho_t$ computed from target segmentation masks,
enabling fine-grained evaluation and visibility-stratified
curriculum training.
This systematic stratification distinguishes PeekTrack
from prior benchmarks where occlusions arise incidentally
without explicit regime categorization.

\noindent\textbf{Recovery-Aware Expert Demonstrations.}
Beyond nominal target-following trajectories, PeekTrack includes expert demonstrations of active tracking recovery.
Starting from perturbed UAV states, the expert executes corrective control commands in the physics simulator to restore target observation while accounting for flight dynamics and surrounding obstacles.
Unlike offline perturbations of reference trajectories, these demonstrations capture the closed-loop interaction between corrective actions, realized UAV motion, and subsequent visual observations under degraded visibility.

\noindent\textbf{Closed-Loop Evaluation Protocol.}
PeekTrack provides 248 held-out evaluation routes spanning seen environments and an unseen environment to assess both route-level and cross-environment generalization.
All methods interact with the simulation through executed control commands and receive only egocentric observations, with no access to ground-truth target states.
We distinguish occlusion, where obstacles reduce visibility while the target remains within the camera frustum, from out-of-frame events where the target exits the field of view entirely.
Evaluation metrics and detailed collection procedures are provided in \S\ref{sec:experiments}.

\subsection{Training Strategy}
\label{sec:training}

\noindent\textbf{Two-stage visibility curriculum.}
Training directly on mixed-visibility data forces
the model to simultaneously learn basic visuomotor
coordination and occlusion reasoning, leading to
interference.
We adopt a two-stage curriculum:

\textbf{Stage 1} trains exclusively on
predominantly-visible trajectories
($\rho^{\mathrm{GT}}\geq0.98$)
for 80 epochs, allowing the model to acquire
fundamental tracking skills and establish baseline
cross-stream coordination. Since the visibility estimator is not yet trained in Stage 1,
VMAC is conditioned on ground-truth historical visibility
during this stage only.

\textbf{Stage 2} fine-tunes on the full dataset
mixing all visibility strata,
teaching the model to adaptively modulate attention
under occlusion and maintain prediction accuracy
through blind gaps. 
Stage 2 first warms up the estimator for five epochs,
then jointly fine-tunes all modules;
at deployment, VMAC relies solely on the mask-based estimates.
Stage 2 initializes from the Stage 1 checkpoint
with reduced learning rate to avoid catastrophic
forgetting.

\noindent\textbf{Training objectives.}
The model is trained with frozen VideoMAE visual
encoder weights and joint optimization of all other
trainable modules~\cite{tong2022videomae}.
During joint training, the composite loss combines:
\begin{equation}
\mathcal{L}
=
\alpha_w \mathcal{L}_{\mathrm{world}}
+ \alpha_a \mathcal{L}_{\mathrm{action}}
+ \alpha_v \mathcal{L}_{\mathrm{vis}},
\label{eq:training_loss}
\end{equation}
where $\mathcal{L}_{\mathrm{world}}$ combines SmoothL1 regression on
relative position and bounding-box size with a cosine loss on relative
yaw, averaged over valid prediction steps.
$\mathcal{L}_{\mathrm{vis}}$ is a weighted MSE between estimated and
ground-truth visibility over the $T$ input frames, up-weighting
low-visibility frames ($w{=}2$ for $\rho\leq0.95$, $w{=}0.2$ otherwise) to compensate for their scarcity. $\mathcal{L}_{\mathrm{action}}$
is the action imitation loss computed over
the ten-step control trajectory:
\begin{equation}
\begin{aligned}
\mathcal{L}_{\mathrm{action}}
=
\sum_{k=1}^{10}w_k\Bigg[
&
\operatorname{SmoothL1}\!\left(
\frac{\hat{\mathbf{v}}_k}{6},
\frac{\mathbf{v}_k^{\mathrm{GT}}}{6}
\right)\\
&+
\left(
1-\cos(\hat{\psi}_k-\psi_k^{\mathrm{GT}})
\right)
\Bigg],
\end{aligned}
\label{eq:action_loss}
\end{equation}
where
$w_k=0.9^{k-1}/\sum_{j=1}^{10}0.9^{j-1}$
exponentially down-weights distant steps,
$\hat{\mathbf{v}}_k$ and $\mathbf{v}_k^{\mathrm{GT}}$
are predicted and ground-truth velocities
(normalized by 6 m/s), and
$\hat{\psi}_k$ and $\psi_k^{\mathrm{GT}}$
are predicted and ground-truth heading angles.

\section{Experiments}
\label{sec:experiments}

\subsection{Datasets and Evaluation Metrics}

\noindent\textbf{Dataset.}
We train and evaluate all methods on PeekTrack \S\ref{sec:dataset}.
All learned models use the same expert-demonstration training split,
and closed-loop evaluation is conducted on the fixed set of 248 held-out routes,
including held-out routes in seen environments and routes in an unseen environment. Target masks are generated by ReferDINO~\cite{Liang_2025_ICCV} during training, while closed-loop evaluation uses simulator-provided
ground-truth masks to isolate tracking performance
from segmentation errors.

\noindent\textbf{Evaluation Metrics.}
We evaluate closed-loop tracking in terms of task completion, visibility maintenance, and occlusion recovery.
Tracking Success Rate (SR) is the fraction of collision-free routes with target visibility $\geq 0.25$ for at least 80\% of the prescribed duration and successful target tracking at route completion.
We report $\mathrm{SR}_{\mathrm{R}}$ on held-out routes in seen environments and $\mathrm{SR}_{\mathrm{E}}$ on routes in unseen environments.
Occlusion Success Rate (O-SR) uses the same route-level criterion on a predefined subset of occlusion-challenging routes.
Visibility Rate (VR) is the time-weighted mean target visibility normalized by the prescribed route duration.
Reacquisition Success Rate (RSR) is the fraction of target losses due to occlusion that result in sustained reacquisition, with unrecovered events counted as failures.
Relative Distance Growth (RDG) measures the average increase in UAV--target distance normalized by the initial tracking distance.

\subsection{Implementation Details}

We train Peekaboo using the AdamW optimizer with a batch size of 32 and weight decay of $10^{-5}$.
The loss weights are set to $\alpha_w=1.0$, $\alpha_a=2.0$, and $\alpha_v=1.0$.
Stage~1 is trained for 80 epochs with a 5-epoch warm-up and a peak learning rate of $5\times10^{-5}$.
Stage~2 initializes from the epoch-80 checkpoint of Stage~1 and trains the visibility estimator alone for 5 epochs, followed by 30 epochs of joint training.
The learning rates in Stage~2 are $10^{-5}$ for the backbone, $3\times10^{-5}$ for the prediction heads, and $10^{-4}$ for the visibility estimator.
We employ cosine learning rate decay to $10^{-6}$ and BF16 mixed precision.
All experiments are conducted on four NVIDIA RTX PRO 6000 GPUs.

\begin{table*}[t]
\centering
\caption{\textbf{Closed-loop tracking comparison on PeekTrack.}
O-SR denotes the tracking success rate on occlusion-challenging
scenarios, VR denotes average target visibility, RSR denotes the reacquisition success rate, and RDG denotes relative distance growth.
$\uparrow$ / $\downarrow$ indicate higher / lower is better. Best and second-best results are highlighted
in bold and underlined, respectively. Expert (Reference) provides VR and RDG measurements
from the expert trajectories used for route collection
and is not included in the method ranking.
All values are reported in \%.}
\label{tab:main_comparison}

\footnotesize
\setlength{\tabcolsep}{4.5pt}
\renewcommand{\arraystretch}{1.15}

\begin{tabular}{@{}lp{2.7cm}*{10}{c}@{}}
\toprule

& & \multicolumn{5}{c}{\textbf{Route-Level Generalization}}
    & \multicolumn{5}{c}{\textbf{Environment-Level Generalization}} \\

\cmidrule(lr){3-7}
\cmidrule(lr){8-12}

\textbf{Method}
& \textbf{Paradigm}
& SR$\uparrow$
& O-SR$\uparrow$
& VR$\uparrow$
& RSR$\uparrow$
& RDG$\downarrow$
& SR$\uparrow$
& O-SR$\uparrow$
& VR$\uparrow$
& RSR$\uparrow$
& RDG$\downarrow$ \\

\midrule

Expert (Reference)
& --
& -- & -- & 91.98 & -- & 0.00
& -- & -- & 85.28 & -- & 5.15 \\

\midrule

Eva-Tracker~\cite{eva}
& Trajectory Optimization
& 14.52 & 18.18 & 40.01 & 65.00 & \textbf{35.89}
& 8.87 & 10.00 & 52.20 & 62.75 & \textbf{21.52} \\

Elastic Tracker~\cite{elastic_tracker}
& Trajectory Optimization
& \underline{52.42} & 45.45 & \underline{71.56} & \underline{81.25} & \underline{71.04}
& \underline{27.42} & \textbf{31.00} & 60.75 & \textbf{72.00} & 44.20 \\

\midrule

YOPOv2-Tracker~\cite{yopo}
& Learning-based\newline Planning
& 29.84 & 28.28 & 66.14 & 68.89 & 111.70
& \underline{27.42} & \underline{27.00} & \textbf{64.66} & 64.81 & \underline{38.81} \\

\midrule

OA-VAT~\cite{oa_vat}
& Modular Tracking\newline + Planning
& \textbf{63.71} & \textbf{70.71} & \textbf{81.71} & 75.00 & 125.22
& 26.61 & \textbf{31.00} & \underline{64.52} & 50.00 & 56.25 \\

\midrule

\textbf{Peekaboo (Ours)}
& World--Action Model
& \underline{52.42} & \underline{56.57} & 67.33 & \textbf{95.83} & 89.91
& \textbf{28.23} & \underline{27.00} & 60.64 & \underline{65.45} & 41.82 \\

\bottomrule
\end{tabular}
\end{table*}

\subsection{Closed-Loop Tracking Performance}
\label{sec:main_results}
\begin{figure*}[t]
    \centering
    \includegraphics[width=0.76\textwidth]{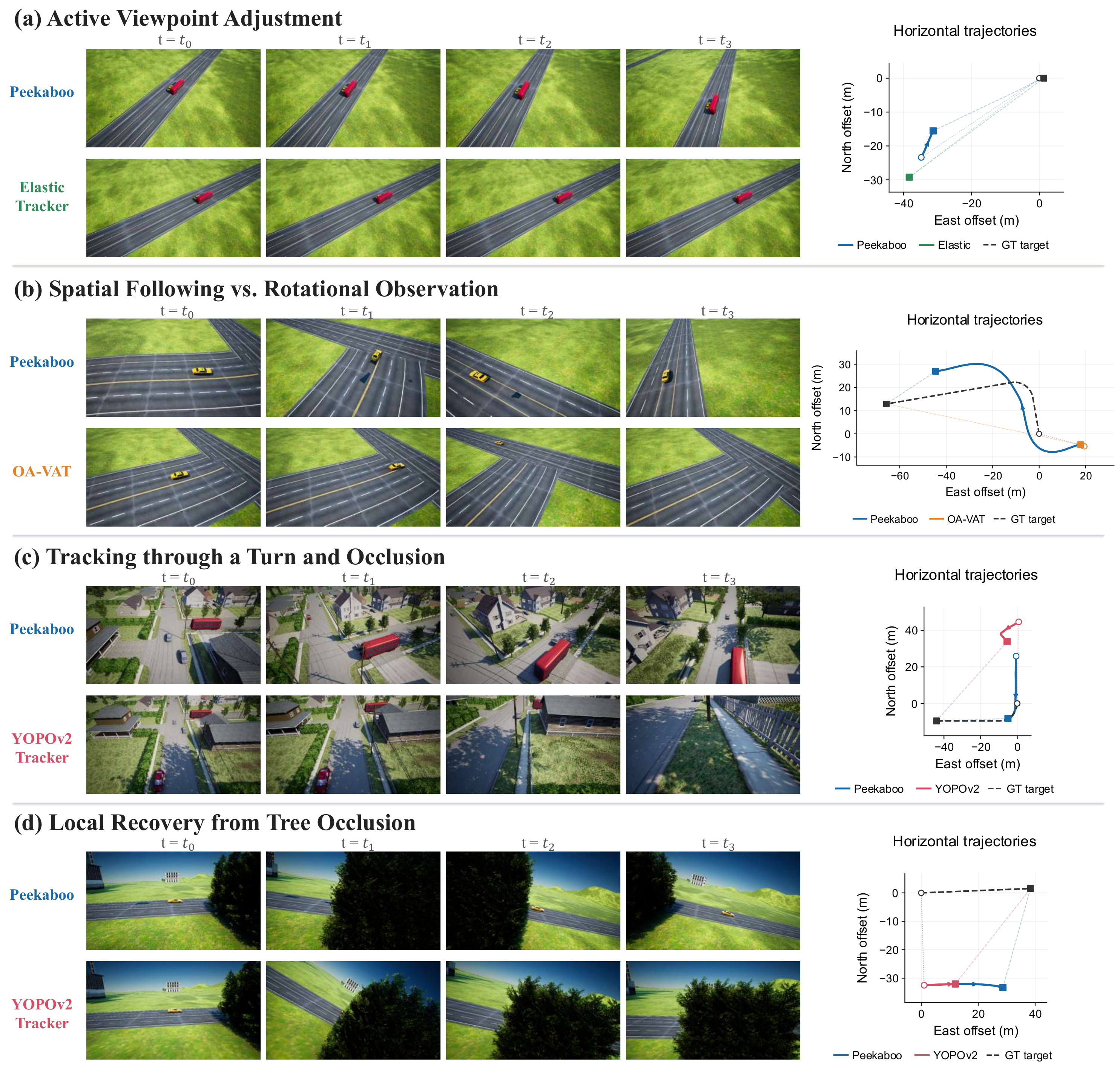}
    \caption{
        Qualitative comparison of closed-loop tracking under occlusion. UAV observations and corresponding UAV--target trajectories highlight
        differences in active viewpoint adjustment, spatial following, and target reacquisition across methods.
    }
    \label{fig:qualitative}
\end{figure*}

Table~\ref{tab:main_comparison} compares Peekaboo with existing
tracking methods under route-level and environment-level
generalization settings.
On held-out routes in seen environments, OA-VAT achieves the highest
SR, O-SR, and VR, but at the cost of the largest RDG, reaching
125.22\%. Qualitative results in Fig.~\ref{fig:qualitative} show that
OA-VAT often maintains visibility through near-stationary rotations
rather than sustained spatial following, which partly accounts for
its large distance growth. Peekaboo instead shows its clearest
advantage in occlusion recovery. It matches Elastic Tracker in SR
and improves O-SR by 11.12 percentage points, while attaining the
highest RSR of 95.83\%, exceeding Elastic Tracker and OA-VAT by
14.58 and 20.83 percentage points, respectively. Figure~\ref{fig:qualitative} further illustrates Peekaboo's corrective
maneuvers for restoring target visibility after occlusion.

In the unseen Neighborhood environment, SR decreases for all methods.
Peekaboo achieves the highest SR of 28.23\%, although its lead over Elastic Tracker is only 0.81 percentage points, and maintains a lower
RDG than Elastic Tracker and OA-VAT. Nevertheless, Elastic Tracker surpasses Peekaboo on O-SR and RSR by 4.00 and 6.55 percentage points, respectively. Peekaboo therefore provides competitive overall
tracking and spatial following in unseen environments, while its occlusion-specific performance still trails Elastic Tracker. Overall, these results highlight the need to evaluate target observability, occlusion recovery, and spatial following jointly in closed-loop
active tracking.

\subsection{Ablation Study}

\begin{table}[t]
\centering
\caption{\textbf{Ablation of VMAC components.}
We examine the individual and combined effects of channel-wise output gating and visibility-conditioned attention modulation.
All values are reported in \%.}
\label{tab:vmac_ablation}

\footnotesize
\setlength{\tabcolsep}{1.8pt}
\renewcommand{\arraystretch}{1.2}

\begin{tabularx}{\columnwidth}
{@{}>{\raggedright\arraybackslash}p{0.45\columnwidth}
*{5}{>{\centering\arraybackslash}X}@{}}
\toprule
\textbf{Attention Mechanism}
& SR$_R$$\uparrow$
& SR$_E$$\uparrow$
& O-SR$\uparrow$
& VR$\uparrow$
& RSR$\uparrow$ \\
\midrule

Standard Cross-Attention
& 37.90 & 16.13 & 30.15 & 60.93 & 64.79 \\

Gated Cross-Attention
& 26.61 & 22.58 & 25.63 & 59.18 & 65.98 \\

Visibility-Modulated
& 37.90 & 16.13 & 25.63 & 60.74 & 63.12 \\

\midrule
\textbf{Peekaboo (full VMAC)}
& \textbf{52.42}
& \textbf{28.23}
& \textbf{41.71}
& \textbf{64.60}
& \textbf{79.61} \\

\bottomrule
\end{tabularx}
\end{table}

\noindent\textbf{Effect of VMAC Components.}
Table~\ref{tab:vmac_ablation} examines the roles of
visibility-conditioned attention modulation and channel-wise output gating. Using either mechanism alone does not consistently improve generalization to unseen routes and environments. In particular, gating alone substantially reduces $SR_R$, while attention modulation alone leaves both $SR_R$ and $SR_E$ unchanged. Combining the two mechanisms yields the best overall generalization performance: compared with standard cross-attention, VMAC improves $SR_R$ and $SR_E$ by 14.52 and 12.10 percentage points, respectively, with consistent gains in O-SR and VR.

This complementarity is consistent with the distinct roles of the two mechanisms. Attention modulation selects relevant world features under changing
visibility. Output gating regulates their injection into action planning.
VMAC also achieves the highest RSR of 79.61\%, indicating
improved occlusion recovery alongside stronger generalization to unseen routes and environments. These gains suggest that effective recovery requires coordinating both stages of cross-stream interaction: attention modulation increases access to reliable historical world features, whereas output gating regulates their influence on action planning. Without this joint regulation, selectively retrieved information may be insufficiently integrated, or unfiltered cross-stream features may interfere with control.

\begin{table}[t]
\centering
\caption{\textbf{Ablation of training strategies.}
We evaluate the effects of the two-stage curriculum
and visibility loss reweighting (VisRW) on closed-loop tracking.
All values are reported in \%.}
\label{tab:training_ablation}

\footnotesize
\setlength{\tabcolsep}{1.8pt}
\renewcommand{\arraystretch}{1.2}

\begin{tabularx}{\columnwidth}
{@{}>{\raggedright\arraybackslash}p{0.45\columnwidth}
*{5}{>{\centering\arraybackslash}X}@{}}
\toprule
\textbf{Training Strategy}
& SR$_R$$\uparrow$
& SR$_E$$\uparrow$
& O-SR$\uparrow$
& VR$\uparrow$
& RSR$\uparrow$ \\
\midrule

Single-stage Joint Training
& 34.68 & 23.39 & 28.64 & 60.30 & 62.63 \\

Two-stage Training
& 50.00 & \textbf{29.84} & 41.21 & 64.26 & 72.82 \\

\midrule
\textbf{Peekaboo (Two-stage VisRW)}
& \textbf{52.42}
& 28.23
& \textbf{41.71}
& \textbf{64.60}
& \textbf{79.61} \\

\bottomrule
\end{tabularx}
\end{table}

\noindent\textbf{Effect of Training Strategies.}
Table~\ref{tab:training_ablation} shows that two-stage training accounts for most of the improvement over single-stage training, increasing $SR_R$ from 34.68\% to 50.00\% and O-SR from 28.64\% to 41.21\%, while also improving $SR_E$, VR, and RSR. These gains suggest that learning stable tracking and control behaviors under high visibility before adapting to mixed-visibility conditions provides a more effective optimization path than jointly learning all behaviors from the outset.

Visibility reweighting provides targeted benefits, improving RSR from 72.82\% to 79.61\% and $SR_R$ from 50.00\% to 52.42\%, with marginal changes in O-SR and VR and a slight decrease in $SR_E$. Visibility reweighting addresses the scarcity of occlusion windows in the training data. Since most tracking windows contain little or no occlusion, the unweighted visibility-prediction loss is dominated by high-visibility cases and may not adequately capture visibility degradation. Increasing the contribution of low-visibility windows encourages the model to better learn these rare but critical changes. The resulting 6.79 percentage-point gain in RSR provides direct evidence of improved occlusion recovery. The slight decrease in $SR_E$, however, suggests a mild trade-off in cross-environment generalization. This may be because upweighting scarce occlusion windows amplifies environment-specific patterns in the training scenes. Overall, staged optimization delivers the dominant gain, whereas visibility reweighting further improves recovery at a slight cost in $SR_E$.
\section{Conclusion}
\label{sec:conclusion}

We presented Peekaboo, a visibility-adaptive world--action
framework for UAV active tracking under occlusion.
By coordinating predictive world modeling with action
generation, VMAC enables the model to exploit reliable
historical observations when current visual evidence
degrades, while regulating cross-stream information
exchange for control.
We further introduced PeekTrack, a benchmark providing
visibility-stratified expert demonstrations and systematic
closed-loop evaluation across diverse motion--occlusion
conditions and environments.
Experiments demonstrate strong occlusion recovery,
with Peekaboo achieving a 95.83\% reacquisition success
rate on held-out routes, exceeding the strongest baseline
by 14.58 percentage points.
Results demonstrate that visibility-adaptive coordination improves occlusion recovery in UAV active tracking, while PeekTrack provides a foundation for future research on robust tracking and recovery under degraded observations.

\par
{
    \small
    \bibliographystyle{ieeenat_fullname}
    \bibliography{main}
}

\clearpage
\setcounter{page}{1}
\appendix
\twocolumn[
\begin{center}
    \Large\textbf{Appendix}
\end{center}
]

\setcounter{section}{0}
\renewcommand{\thesection}{\Alph{section}}

\section{Implementation and Evaluation Details}
\label{sec:sup_impl}

\subsection{Training and Inference Details}

\noindent\textbf{Architecture and Parameterization.}
Peekaboo takes $T=10$ RGB and target mask frames at $320 \times 576$ resolution together with the $T_d=3$ latest depth frames at $160 \times 288$.
The world stream uses hidden dimension $d_w=1152$ with 12 attention heads, and the action stream uses $d_a=640$ with 8 heads.
The visibility estimator maps pooled target masks to per-frame scores via a lightweight MLP, while each output gate is produced by a compact MLP conditioned on the latest query feature and $\hat{\rho}_t$.
The attention bias parameters $\beta_{0,h}^{(l)}$ and $\beta_{1,h}^{(l)}$ use Softplus parameterization to enforce positivity.
To encode the control context $c_t$, a 640-dimensional GRU processes up to 8 committed command segments along with the time offset until the predicted action sequence begins execution. The resulting embedding is added to all action tokens.

\noindent\textbf{Closed-Loop Evaluation Protocol.}
During closed-loop evaluation, all methods start from the same saved initial UAV and camera state under identical scene conditions and control subsequent UAV motion autonomously.
Each rollout runs until the prescribed duration $D_r$ and terminates early with executed duration $\tau_r < D_r$ only if a collision occurs or the UAV exceeds the 80 m altitude limit.
Temporary occlusion or out-of-frame events do not end the rollout, allowing policies to attempt target recovery.

\noindent\textbf{Shared Target Observations.}
To ensure a fair comparison during closed-loop evaluation, all methods receive target observations derived from a shared visible-target ground-truth mask. At each step, the simulator provides a binary mask containing only the target's visible pixels, synchronized with the egocentric RGB and depth frames. Each method maps this mask to its native input interface. Peekaboo and its variants directly process the binary mask, whereas OA-VAT takes the tight 2D bounding box enclosing the visible region. Elastic Tracker, Eva-Tracker, and YOPOv2-Tracker obtain target position measurements by back-projecting valid depth samples within the mask using the camera calibration and UAV pose. Under partial occlusion, observations for all methods are therefore derived solely from the visible target region. During full occlusion or out-of-frame events, the mask becomes empty, requiring each policy to rely on its own prediction and recovery mechanism.

\noindent\textbf{Inference Efficiency.}
We benchmark model forward latency with batch size 1 under BF16 mixed precision on a single NVIDIA RTX PRO 6000 GPU, covering the full visual encoders and dual-stream network.
A single forward pass outputting all 10 future actions takes 28.34 ms on average, corresponding to 35.28 forward passes per second.

\noindent\textbf{Code and Benchmark Availability.}
We will publicly release the PeekTrack benchmark, along with the complete training, inference, and evaluation code, model checkpoints, and configurations.

\subsection{Evaluation Metrics}
\label{sec:sup_metrics}

Let $\mathcal{R}$ denote a set of evaluation routes, corresponding to either an individual split or the combined 248 evaluation routes.
For each route $r$, $D_r$ and $\tau_r$ denote the prescribed and executed durations, respectively, and $\rho_r(t)$ denotes ground-truth target visibility.
We set $\rho_r(t)=0$ for $t>\tau_r$.
Let $c_r$ indicate collision-free route completion, and define $V_r=\int_0^{D_r}\mathbb{I}[\rho_r(t)\geq0.25]\,dt$.
The route success indicator is
\begin{equation}
\begin{aligned}
s_r ={}&
c_r\,\mathbb{I}[V_r\geq0.8D_r]\\
&\cdot\mathbb{I}\left[
\min_{t\in[D_r-0.3,D_r]}\rho_r(t)\geq0.80
\right].
\end{aligned}
\end{equation}
Tracking Success Rate (SR) is the mean of $s_r$ over $\mathcal{R}$, while Occlusion Success Rate (O-SR) applies the same criterion to the fixed occlusion-challenging subset $\mathcal{R}_{\mathrm{occ}}$, containing 99 seen and 100 unseen routes.

Visibility Rate (VR) aggregates target visibility over the prescribed route durations:
\begin{equation}
\mathrm{VR}(\mathcal{R})=
\frac{
\sum_{r\in\mathcal{R}}
\int_0^{\tau_r}\rho_r(t)\,dt
}{
\sum_{r\in\mathcal{R}}D_r
}.
\end{equation}

\begin{table*}[t]
\centering
\caption{\textbf{Training window distribution across trajectory-level visibility regimes.}
Regimes reflect the visibility category of each source trajectory rather than the instantaneous visibility of individual windows.}
\label{tab:sup_training_distribution}
\footnotesize
\setlength{\tabcolsep}{11pt}
\renewcommand{\arraystretch}{1.15}
\begin{tabular}{@{}lrrrrrr@{}}
\toprule
\textbf{Metric} & PV & PO & SFO & MFO & LFO & \textbf{Total} \\
\midrule
Windows
& 88,935 & 70,960 & 12,495 & 9,080 & 13,030 & \textbf{194,500} \\
Share (\%)
& 45.72 & 36.48 & 6.42 & 4.67 & 6.70 & \textbf{100.00} \\
\bottomrule
\end{tabular}
\end{table*}

\begin{table*}[t]
\centering
\caption{\textbf{Motion--occlusion distribution of the PeekTrack evaluation splits.}
Core routes in both splits form a balanced $4\times 5$ grid with 6 routes per cell, supplemented by 4 Corner Challenge routes.}
\label{tab:sup_distribution}

\footnotesize
\setlength{\tabcolsep}{5.5pt}
\renewcommand{\arraystretch}{1.15}

\begin{tabular}{@{}l*{12}{r}@{}}
\toprule
& \multicolumn{6}{c}{\textbf{Route-Level Generalization}}
& \multicolumn{6}{c}{\textbf{Environment-Level Generalization}} \\
\cmidrule(lr){2-7} \cmidrule(lr){8-13}
\textbf{Motion Pattern}
& PV & PO & SFO & MFO & LFO & Total
& PV & PO & SFO & MFO & LFO & Total \\
\midrule
Straight / Lane Change & 6 & 6 & 6 & 6 & 6 & 30 & 6 & 6 & 6 & 6 & 6 & 30 \\
Stop-and-Go            & 6 & 6 & 6 & 6 & 6 & 30 & 6 & 6 & 6 & 6 & 6 & 30 \\
Turning                & 6 & 6 & 6 & 6 & 6 & 30 & 6 & 6 & 6 & 6 & 6 & 30 \\
Turn + Speed           & 6 & 6 & 6 & 6 & 6 & 30 & 6 & 6 & 6 & 6 & 6 & 30 \\
Corner Challenge       & 1 & 0 & 0 & 0 & 3 & 4  & 0 & 1 & 0 & 0 & 3 & 4  \\
\midrule
\textbf{Total}
& \textbf{25} & \textbf{24} & \textbf{24} & \textbf{24} & \textbf{27} & \textbf{124}
& \textbf{24} & \textbf{25} & \textbf{24} & \textbf{24} & \textbf{27} & \textbf{124} \\
\bottomrule
\end{tabular}
\end{table*}

For Reacquisition Success Rate (RSR), we consider occlusion-induced loss events with visibility $\rho\leq0.05$ sustained for at least $0.2$ s, where the cause is determined at loss onset.
Successful reacquisition requires visibility $\rho\geq0.25$ and a visible-area ratio of at least $10^{-4}$, both sustained for $0.5$ s.
Let $\mathcal{E}(\mathcal{R})$ denote the resulting event set. Then
\begin{equation}
\mathrm{RSR}(\mathcal{R})=
\frac{
\sum_{e\in\mathcal{E}(\mathcal{R})}
\mathbb{I}[e\text{ is recovered}]
}{
|\mathcal{E}(\mathcal{R})|
}.
\end{equation}
Events remain active until sustained recovery or termination, including when occlusion is followed by an out-of-frame interval.
Initially unacquired targets are excluded, and RSR is undefined when no qualifying event occurs.

Finally, Relative Distance Growth (RDG) measures positive changes in horizontal UAV--target distance:
\begin{equation}
\mathrm{RDG}(\mathcal{R})=
\frac{1}{|\mathcal{R}|}
\sum_{r\in\mathcal{R}}
\frac{1}{N_r}
\sum_{k=1}^{N_r}
\frac{(d_{r,k}-d_{r,0})_+}{d_{r,0}},
\end{equation}
where $(x)_+=\max(0,x)$, $d_{r,0}$ is the initial distance, and $N_r$ is the number of executed samples at 10 Hz.
Route-level values are averaged equally without extrapolating beyond termination.

\section{PeekTrack Benchmark Details}
\label{sec:sup_benchmark}

\subsection{Dataset Construction and Splits}

We build PeekTrack in ProjectAirSim using Unreal Engine 5.2.
For each annotated frame, ground-truth visibility $\rho_t^{\mathrm{GT}}$ is computed as the ratio of the target's visible segmentation pixels in the rendered scene to its full unoccluded pixel area rendered at the same camera and target poses. PeekTrack includes 1,375 distinct training routes collected in the seen environment.
Along the same road segments, we collect multiple target motion patterns and occlusion regimes to prevent models from associating specific scenes with particular motion or occlusion conditions.
Held-out evaluation routes in the seen environment are placed on road segments excluded from training.
To construct each evaluation route, we first specify the target vehicle's road path, speed profile, and occluder layout.
Based on trial-collected frames and ground-truth visibility, we iteratively refine the UAV's reference following viewpoint.
Once the route is verified, we fix its expert reference trajectory and assign the visibility regime according to the occlusion durations observed along that trajectory.
Each route is then saved with its fixed scene setup, target trajectory, initial UAV and camera state, and prescribed duration $D_r$.

\subsection{Training and Evaluation Distributions}

Table~\ref{tab:sup_training_distribution} reports the distribution of the 194,500 training windows generated from the 1,375 training routes across the five trajectory-level visibility regimes.
Predominantly visible and partially occluded trajectories account for the majority of windows, whereas full-occlusion regimes represent a smaller share, motivating the two-stage visibility curriculum and visibility loss reweighting in the main paper.

Table~\ref{tab:sup_distribution} summarizes the motion--occlusion breakdown of the seen and unseen evaluation splits.
As defined in the main paper, the core routes in both splits form a balanced $4 \times 5$ grid with 6 routes per cell, enabling joint evaluation across unoccluded and occluded conditions under diverse motion patterns.
In addition, each split includes 4 \emph{Corner Challenge} routes dominated by prolonged full occlusion to further evaluate tracking robustness in complex scenarios.

\begin{table*}[t]
\centering
\caption{\textbf{Tracking success rate (SR$\uparrow$) across target motion patterns.}
Each split includes 30 routes for Straight, Stop-and-Go (Stop-Go), Turning, and Turn + Speed (Turn+Spd), and 4 routes for Corner Challenge (Corner).
$\uparrow$ indicates higher is better.
Best and second-best results are highlighted in bold and underlined, respectively.
All values are reported in \%.}
\label{tab:sup_motion_sr}

\footnotesize
\setlength{\tabcolsep}{4.5pt}
\renewcommand{\arraystretch}{1.15}

\begin{tabular}{@{}l*{10}{c}@{}}
\toprule
& \multicolumn{5}{c}{\textbf{Route-Level Generalization}}
& \multicolumn{5}{c}{\textbf{Environment-Level Generalization}} \\
\cmidrule(lr){2-6} \cmidrule(lr){7-11}
\textbf{Method}
& Straight & Stop-Go & Turning & Turn+Spd & Corner
& Straight & Stop-Go & Turning & Turn+Spd & Corner \\
\midrule
Eva-Tracker
& 23.33 & 26.67 & 3.33 & 6.67 & 0.00
& 13.33 & 16.67 & 3.33 & 3.33 & 0.00 \\
Elastic Tracker
& \textbf{66.67} & \textbf{90.00} & 26.67 & \underline{33.33} & 0.00
& 33.33 & 26.67 & \textbf{33.33} & \underline{20.00} & 0.00 \\
YOPOv2-Tracker
& 46.67 & 20.00 & 30.00 & 23.33 & \underline{25.00}
& 26.67 & 33.33 & \underline{16.67} & \textbf{33.33} & \textbf{25.00} \\
OA-VAT
& 50.00 & \underline{73.33} & \textbf{70.00} & \textbf{63.33} & \textbf{50.00}
& \underline{43.33} & \textbf{53.33} & 6.67 & 6.67 & 0.00 \\
\midrule
\textbf{Peekaboo (Ours)}
& \underline{63.33} & 70.00 & \underline{43.33} & \underline{33.33} & \textbf{50.00}
& \textbf{46.67} & \underline{43.33} & 6.67 & \underline{20.00} & 0.00 \\
\bottomrule
\end{tabular}
\end{table*}

\begin{table*}[t]
\centering
\caption{\textbf{Tracking success rate (SR$\uparrow$) across occlusion regimes.}
Route counts per regime follow Table~\ref{tab:sup_distribution}.
$\uparrow$ indicates higher is better.
Best and second-best results are highlighted in bold and underlined, respectively.
All values are reported in \%.}
\label{tab:sup_occ_sr}

\footnotesize
\setlength{\tabcolsep}{7.5pt}
\renewcommand{\arraystretch}{1.15}

\begin{tabular}{@{}l*{10}{c}@{}}
\toprule
& \multicolumn{5}{c}{\textbf{Route-Level Generalization}}
& \multicolumn{5}{c}{\textbf{Environment-Level Generalization}} \\
\cmidrule(lr){2-6} \cmidrule(lr){7-11}
\textbf{Method}
& PV & PO & SFO & MFO & LFO
& PV & PO & SFO & MFO & LFO \\
\midrule
Eva-Tracker
& 0.00 & 29.17 & 25.00 & 20.83 & 0.00
& 4.17 & 12.00 & 12.50 & 12.50 & 3.70 \\
Elastic Tracker
& \textbf{80.00} & \textbf{62.50} & 50.00 & 41.67 & 29.63
& 12.50 & 36.00 & \textbf{33.33} & \textbf{41.67} & \underline{14.81} \\
YOPOv2-Tracker
& \underline{36.00} & 29.17 & 29.17 & 29.17 & 25.93
& \underline{29.17} & 36.00 & \underline{16.67} & 29.17 & \textbf{25.93} \\
OA-VAT
& \underline{36.00} & \underline{58.33} & \textbf{87.50} & \textbf{91.67} & \textbf{48.15}
& 8.33 & \textbf{52.00} & \textbf{33.33} & \underline{33.33} & 7.41 \\
\midrule
\textbf{Peekaboo (Ours)}
& \underline{36.00} & \underline{58.33} & \underline{62.50} & \underline{62.50} & \underline{44.44}
& \textbf{33.33} & \underline{40.00} & \textbf{33.33} & \underline{33.33} & 3.70 \\
\bottomrule
\end{tabular}
\end{table*}

\subsection{Expert Demonstration Collection}

\noindent\textbf{Nominal Tracking and Active Recovery.}
All expert demonstrations are generated automatically by a privileged tracking controller with access to simulator states, followed by manual verification to ensure collision-free and natural tracking behavior.
Specifically, the controller uses the target's velocity, image position, and distance to output smooth 3D velocity and yaw commands, keeping the target near the image center at a desired following distance and flight height.
When target visibility stays low over consecutive frames, including under partial occlusion, the expert checks whether small lateral or vertical shifts provide a clearer view than continued normal tracking.
It moves to a new viewpoint only if the shift improves visibility while keeping safe obstacle clearance and a suitable tracking distance.
Once visibility stabilizes, the UAV resumes normal tracking.

\noindent\textbf{Corrective Perturbations.}
To collect corrective actions from off-nominal states, we inject brief random offsets into the executed forward speed, lateral speed, or yaw during selected rollouts, either at random times or near turns.
The offset magnitude and duration are uniformly sampled within fixed ranges.
After the simulator updates the UAV to the perturbed state, the expert recomputes a corrective command.
We record the expert command before the offset as the action label and align it with the observations and target states to form training windows.

\section{Performance across Motion--Occlusion Conditions}
\label{sec:sup_stratified}

\subsection{Route-Level Generalization}

\noindent\textbf{Performance across Motion Patterns.}
Table~\ref{tab:sup_motion_sr} shows that Peekaboo maintains balanced tracking performance across both linear and turning maneuvers in the seen environment, reaching 63.33\% on Straight and 43.33\% on Turning while tying for first on Corner Challenge at 50.00\%.
Although Elastic Tracker excels on linear motions, its success drops to 26.67\% on Turning and 0.00\% on Corner Challenge, which may reflect the fragility of reactive trajectory optimization when rapid heading changes coincide with occlusions.
OA-VAT achieves higher success on turning routes, though as noted in the main paper, this may largely stem from near-stationary yaw observation rather than active spatial following.
By coupling target-state prediction with multi-step control, Peekaboo handles complex turns and corner occlusions more reliably without resorting to passive hovering.

\noindent\textbf{Performance across Occlusion Regimes.}
Table~\ref{tab:sup_occ_sr} highlights that Peekaboo's advantage becomes increasingly evident as occlusion severity grows.
On PV and PO routes, reactive optimization in Elastic Tracker is sufficient to maintain high tracking success.
Once full occlusion occurs, however, Elastic Tracker degrades steadily from 50.00\% on SFO to 29.63\% on LFO, whereas Peekaboo consistently surpasses it across all full-occlusion regimes, achieving 62.50\% on both SFO and MFO and 44.44\% on LFO, closely approaching OA-VAT's 48.15\%.
This contrast suggests that visibility-adaptive coordination is most valuable when current observations fail and control must rely on historical temporal evidence.

\begin{table*}[t]
\centering
\caption{\textbf{Reacquisition success rate (RSR$\uparrow$) across occlusion regimes in the seen environment.}
Recovered over total occlusion-induced loss events are shown in parentheses alongside each percentage.
$\uparrow$ indicates higher is better.
Best and second-best results are highlighted in bold and underlined, respectively.
All values are reported in \%.}
\label{tab:sup_occ_rsr}
\footnotesize
\setlength{\tabcolsep}{0pt}
\renewcommand{\arraystretch}{1.15}
\begin{tabular*}{\textwidth}{@{\extracolsep{\fill}}lcccc@{}}
\toprule
\textbf{Method} & \textbf{PO ($n=24$)} & \textbf{SFO ($n=24$)} & \textbf{MFO ($n=24$)} & \textbf{LFO ($n=27$)} \\
\midrule
Eva-Tracker     & 25.00 (1/4) & \textbf{100.00} (13/13) & 58.33 (7/12) & 45.45 (5/11) \\
Elastic Tracker & \underline{75.00} (3/4) & 85.71 (12/14) & 62.50 (5/8) & \textbf{100.00} (6/6) \\
YOPOv2-Tracker  & 20.00 (1/5) & 81.25 (13/16) & 61.54 (8/13) & \underline{81.82} (9/11) \\
OA-VAT          & 0.00 (0/1) & \underline{93.75} (15/16) & \underline{88.24} (15/17) & 50.00 (9/18) \\
\midrule
\textbf{Peekaboo (Ours)} & \textbf{83.33} (5/6) & \textbf{100.00} (16/16) & \textbf{92.86} (13/14) & \textbf{100.00} (12/12) \\
\bottomrule
\end{tabular*}
\end{table*}

\begin{table*}[t]
\centering
\caption{\textbf{Relative distance growth (RDG$\downarrow$) across target motion patterns in the seen environment.}
Values are measured over executed durations, including unsuccessful and early-terminated routes.
$\downarrow$ indicates lower is better.
Best and second-best results are highlighted in bold and underlined, respectively.
All values are reported in \%.}
\label{tab:sup_motion_rdg}
\footnotesize
\setlength{\tabcolsep}{0pt}
\renewcommand{\arraystretch}{1.15}
\begin{tabular*}{\textwidth}{@{\extracolsep{\fill}}lccccc@{}}
\toprule
\textbf{Method} & \textbf{Straight ($n=30$)} & \textbf{Stop-and-Go ($n=30$)} & \textbf{Turning ($n=30$)} & \textbf{Turn + Speed ($n=30$)} & \textbf{Corner Challenge ($n=4$)} \\
\midrule
Eva-Tracker     & \textbf{23.01} & \underline{23.61} & \textbf{29.00} & \textbf{46.36} & \textbf{197.54} \\
Elastic Tracker & 38.20 & 26.04 & \underline{116.78} & \underline{84.12} & \underline{213.69} \\
YOPOv2-Tracker  & 63.65 & 37.16 & 185.10 & 142.28 & 251.16 \\
OA-VAT          & 66.59 & 64.48 & 187.82 & 165.74 & 247.18 \\
\midrule
\textbf{Peekaboo (Ours)} & \underline{33.51} & \textbf{20.90} & 139.84 & 138.28 & 293.19 \\
\bottomrule
\end{tabular*}
\end{table*}

\noindent\textbf{Occlusion Reacquisition.}
Table~\ref{tab:sup_occ_rsr} further confirms Peekaboo's strength in target recovery, where it achieves the highest RSR across every occlusion regime, reaching 83.33\% on PO, 92.86\% on MFO, and 100.00\% on both SFO and LFO.
Notably, while OA-VAT recovers well from brief occlusions, its reacquisition rate drops to 50.00\% under LFO.
This might be because passive rotational tracking can wait for a target to re-emerge after short gaps, but struggles when extended occlusions require active viewpoint shifts.
Peekaboo instead leverages reliable historical cues through VMAC to infer target motion and execute corrective maneuvers across long observation gaps.

\noindent\textbf{Spatial Following.}
Table~\ref{tab:sup_motion_rdg} evaluates spatial following via RDG over actual executed durations.
Peekaboo maintains tight following on linear motions, achieving the lowest RDG on Stop-and-Go at 20.90\% and ranking second on Straight at 33.51\%, while consistently outperforming OA-VAT and YOPOv2-Tracker across all four core motion patterns.
Although Eva-Tracker reports the lowest RDG overall, this might be largely a byproduct of frequent early terminations that truncate trajectories before substantial distance growth accumulates.
On Corner Challenge, Peekaboo's higher RDG might be because it sustains active recovery maneuvers over longer rollouts rather than losing the target early.

\subsection{Environment-Level Generalization}

\noindent\textbf{Performance across Motion Patterns.}
Table~\ref{tab:sup_motion_sr} shows that environment shift degrades all methods, with distinct failure modes across motion patterns.
Peekaboo transfers best on linear trajectories, leading on Straight at 46.67\% and remaining strong on Stop-and-Go at 43.33\%, which suggests that longitudinal following generalizes well to novel appearances.
However, its success drops to 6.67\% on Turning and 0.00\% on Corner Challenge.
This degradation might be because coupled lateral and yaw maneuvers are more sensitive to unfamiliar road layouts and obstacle placements without prior scene exposure.

\noindent\textbf{Performance across Occlusion Regimes.}
Table~\ref{tab:sup_occ_sr} reveals that Peekaboo generalizes effectively from unoccluded scenes through medium occlusions, leading on PV and SFO at 33.33\% while ranking second on PO at 40.00\% and MFO at 33.33\%.
This indicates that short- to medium-horizon visibility adaptation transfers across environments.
Its primary bottleneck emerges under prolonged full occlusion, where success drops to 3.70\% on LFO, trailing Elastic Tracker and YOPOv2-Tracker.
This might be because extended blind gaps in an unseen environment allow prediction drift to compound with unfamiliar obstacle geometry, which likely contributes to the unseen-environment O-SR gap observed in the main paper.

\begin{figure*}[t]
\centering
\includegraphics[width=0.92\textwidth]{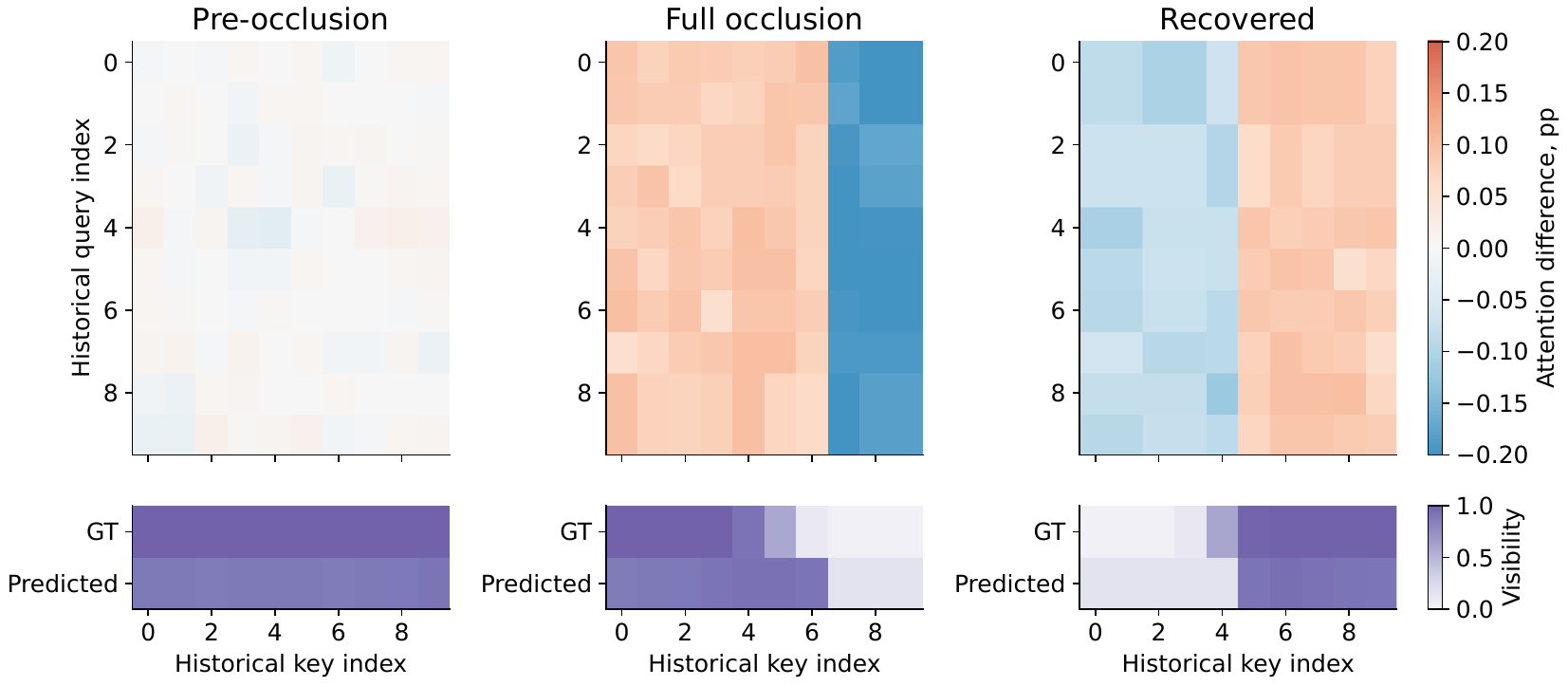}
\caption{Head-averaged $\mathcal{W}\!\to\!\mathcal{A}$ attention probability shifts at layer 11 induced by the visibility bias before occlusion, during full occlusion, and after reacquisition, together with historical ground-truth and predicted visibility.}
\label{fig:sup_d1_attn}
\end{figure*}

\begin{figure*}[t]
\centering
\includegraphics[width=0.92\textwidth]{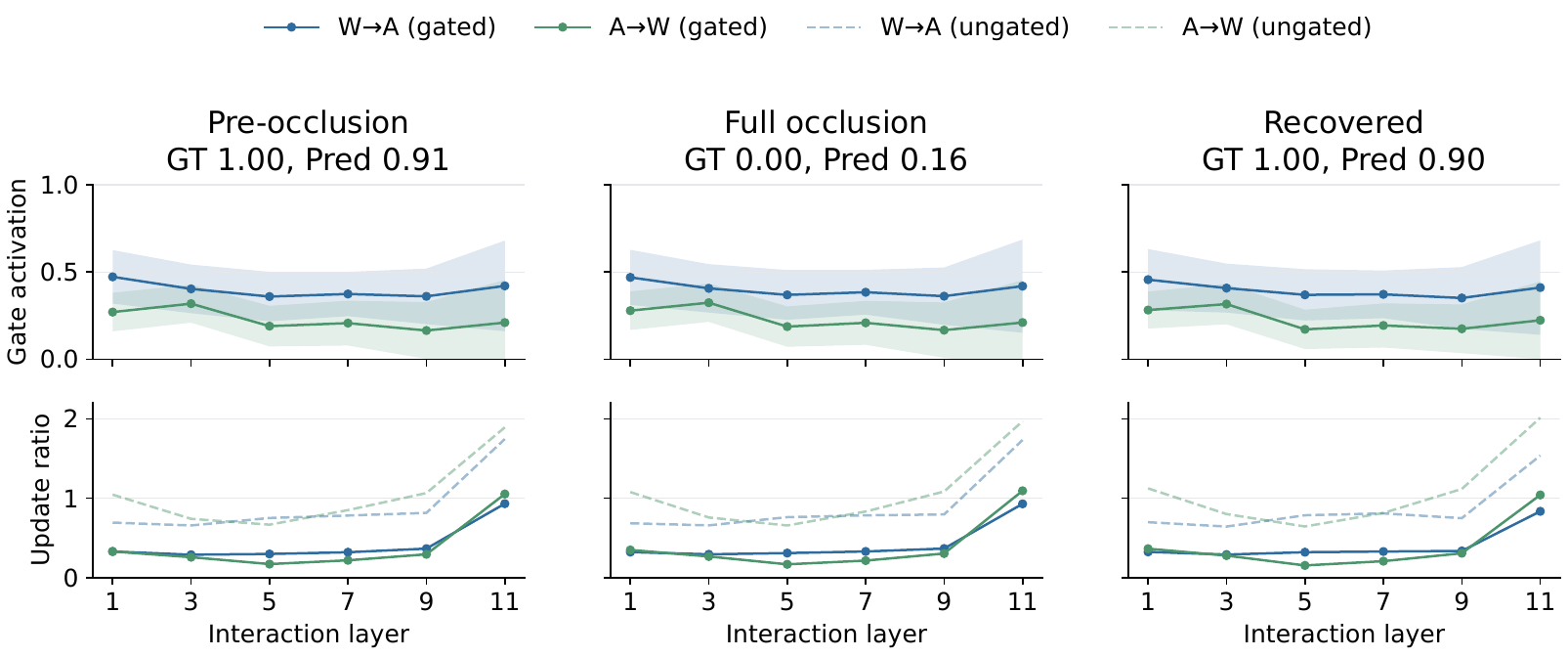}
\caption{Layer-wise gate activations and cross-stream feature update ratios for $\mathcal{W}\!\to\!\mathcal{A}$ and $\mathcal{A}\!\to\!\mathcal{W}$ before occlusion, during full occlusion, and after reacquisition. Shaded bands denote mean $\pm$ SD across channels; solid and dashed curves denote gated and ungated cross-attention updates, respectively.}
\label{fig:sup_d2_gate}
\end{figure*}

\section{Analysis of Visibility-Adaptive Coordination}
\label{sec:sup_vmac}

\subsection{Visibility-Guided Attention Redistribution}

To examine how the visibility bias operates inside VMAC without confounding effects from separate model weights, we keep the queries, keys, and attention masks fixed within the same forward pass of the full model and measure the change in $\mathcal{W}\!\to\!\mathcal{A}$ attention probabilities before and after applying the bias.
Figure~\ref{fig:sup_d1_attn} visualizes these head-averaged probability shifts at layer 11 across three representative stages of a full-occlusion recovery rollout, alongside the corresponding historical ground-truth and predicted visibility.

The bias redistributes attention consistently in the intended direction across occlusion transitions.
Before occlusion, when recent frames remain clearly visible, the attention redistribution is minimal.
During full occlusion, the bias suppresses recently occluded keys and shifts weight toward earlier visible frames, increasing the attention mass placed by the latest query on high-visibility historical frames by 0.327 percentage points.
After target reacquisition, the redistribution shifts back toward newly visible recent observations, raising the attention mass on high-visibility frames by 0.423 percentage points.
Although the per-layer shift is modest rather than a drastic reallocation, it consistently guides cross-stream aggregation toward reliable temporal evidence across all six interaction layers and acts in concert with dynamic output gating, aligning with the complementary gains observed in the main-paper ablation.

\subsection{Asymmetric and Dynamic Output Gating}

We further analyze the bidirectional output gates across all six interaction layers along the same recovery rollout.
Figure~\ref{fig:sup_d2_gate} reports the channel-averaged gate activations and cross-stream feature update ratios, defined as the norm ratio between the gated cross-attention update and the existing stream representation.
Two structural properties stand out.
First, both gates actively regulate cross-stream feature injection, keeping update ratios around 0.39 to 0.42 across stages.
Second, the two directions exhibit clear asymmetry: $\mathcal{W}\!\to\!\mathcal{A}$ maintains a higher average gate activation around 0.40 compared with roughly 0.23 for $\mathcal{A}\!\to\!\mathcal{W}$, matching the asymmetric coordination design where world features provide stronger guidance to action planning while action cues update the world stream more conservatively.

\begin{table}[t]
\centering
\caption{\textbf{Prediction deviations under static output gating.}
Deviations are measured relative to the full model when replacing dynamic output gates with static per-channel reference values across 32 fixed inputs from 8 routes.}
\label{tab:sup_fixed_gate}
\footnotesize
\setlength{\tabcolsep}{0pt}
\renewcommand{\arraystretch}{1.15}
\begin{tabular*}{\columnwidth}{@{\extracolsep{\fill}}lcc@{}}
\toprule
\textbf{Prediction Deviation} & \textbf{Mean} & \textbf{P90} \\
\midrule
Forward velocity MAE (m/s)      & 0.134 & 0.312 \\
Lateral velocity MAE (m/s)      & 0.186 & 0.483 \\
Vertical velocity MAE (m/s)     & 0.016 & 0.073 \\
Yaw MAE (deg)                   & 0.472 & 1.203 \\
Future target position shift (m) & 0.927 & 2.234 \\
\bottomrule
\end{tabular*}
\end{table}

Because channel-averaged gate magnitudes vary little across stages, we test whether the gates perform context-dependent dynamic modulation or merely act as static channel scalers.
On 32 fixed inputs sampled from 8 evaluation routes, we replace the dynamic output gates with static per-layer, per-channel reference values computed from 32 inputs on 8 disjoint routes and measure the resulting deviation from the full model.
Replacing dynamic gating with fixed channel weights causes substantial representation and output shifts: the post-residual LayerNorm feature representations change by an average relative $L_2$ difference of 12.26\% for $\mathcal{W}\!\to\!\mathcal{A}$ and 12.50\% for $\mathcal{A}\!\to\!\mathcal{W}$.
Table~\ref{tab:sup_fixed_gate} summarizes the resulting action and target-position deviations, with mean shifts of 0.134 m/s in forward velocity, 0.186 m/s in lateral velocity, 0.472$^\circ$ in yaw, and 0.927 m in predicted future target position.
These results confirm that the output gates perform meaningful input-dependent modulation conditioned on the evolving stream context rather than static scaling.
%

\end{document}